\documentclass[runningheads]{llncs}

\usepackage[T1]{fontenc}

\usepackage{booktabs}
\usepackage{amssymb}
\usepackage{amsmath}
\usepackage{graphicx,verbatim}
\usepackage{multirow}
\usepackage{mathtools}
\usepackage{hyperref}
\usepackage{cleveref}
\usepackage{siunitx}
\usepackage{float}
\usepackage{xspace}
\usepackage{adjustbox}
\usepackage[table]{xcolor}
\usepackage{colortbl}
\usepackage[margin=1.25in]{geometry}
\newcommand{\eg}{e.g.\xspace}

\definecolor{figfix}{HTML}{8FD19E}
\definecolor{figbad}{HTML}{F7B2AD}
\definecolor{figfixtxt}{HTML}{1E8449}
\definecolor{figbadtxt}{HTML}{C0392B}
\definecolor{meanbg}{gray}{0.90}
\newcommand{\swatch}[1]{\textcolor{#1}{\rule{0.7em}{0.7em}}}

\usepackage[most]{tcolorbox}

\definecolor{cardbg}{HTML}{EFF2F8}
\definecolor{cardrule}{HTML}{C9D0DE}
\definecolor{cardink}{HTML}{111318}
\definecolor{cardmuted}{HTML}{4A5160}
\definecolor{linkblue}{HTML}{2455D6}

\newtcolorbox{titlecard}{%
  colback=cardbg, colframe=cardbg, boxrule=0pt,
  arc=5mm, outer arc=5mm,
  boxsep=0pt, left=7mm, right=7mm, top=5mm, bottom=5mm,
  width=\textwidth,
  before skip=0pt, after skip=4mm
}

\renewenvironment{abstract}{\par\small\noindent\ignorespaces}{\par}

\makeatletter
\def\@maketitle{\markboth{}{}%
  \setbox0=\vbox{\setcounter{@auth}{1}\def\and{\stepcounter{@auth}}%
                 \def\thanks##1{}\@author}%
  \global\value{@inst}=\value{@auth}%
  \global\value{auco}=\value{@auth}%
  \setcounter{@auth}{1}%
  \setbox0=\vbox{\institutename}}
\makeatother

\hypersetup{colorlinks=true, linkcolor=black, citecolor=black,
            filecolor=black, urlcolor=linkblue, breaklinks=true}

\usepackage{array}

\newcommand{\cardlogo}{%
  \IfFileExists{xailab_logo.pdf}{\includegraphics[height=11mm]{xailab_logo.pdf}}{%
  \IfFileExists{xailab_logo.png}{\includegraphics[height=11mm]{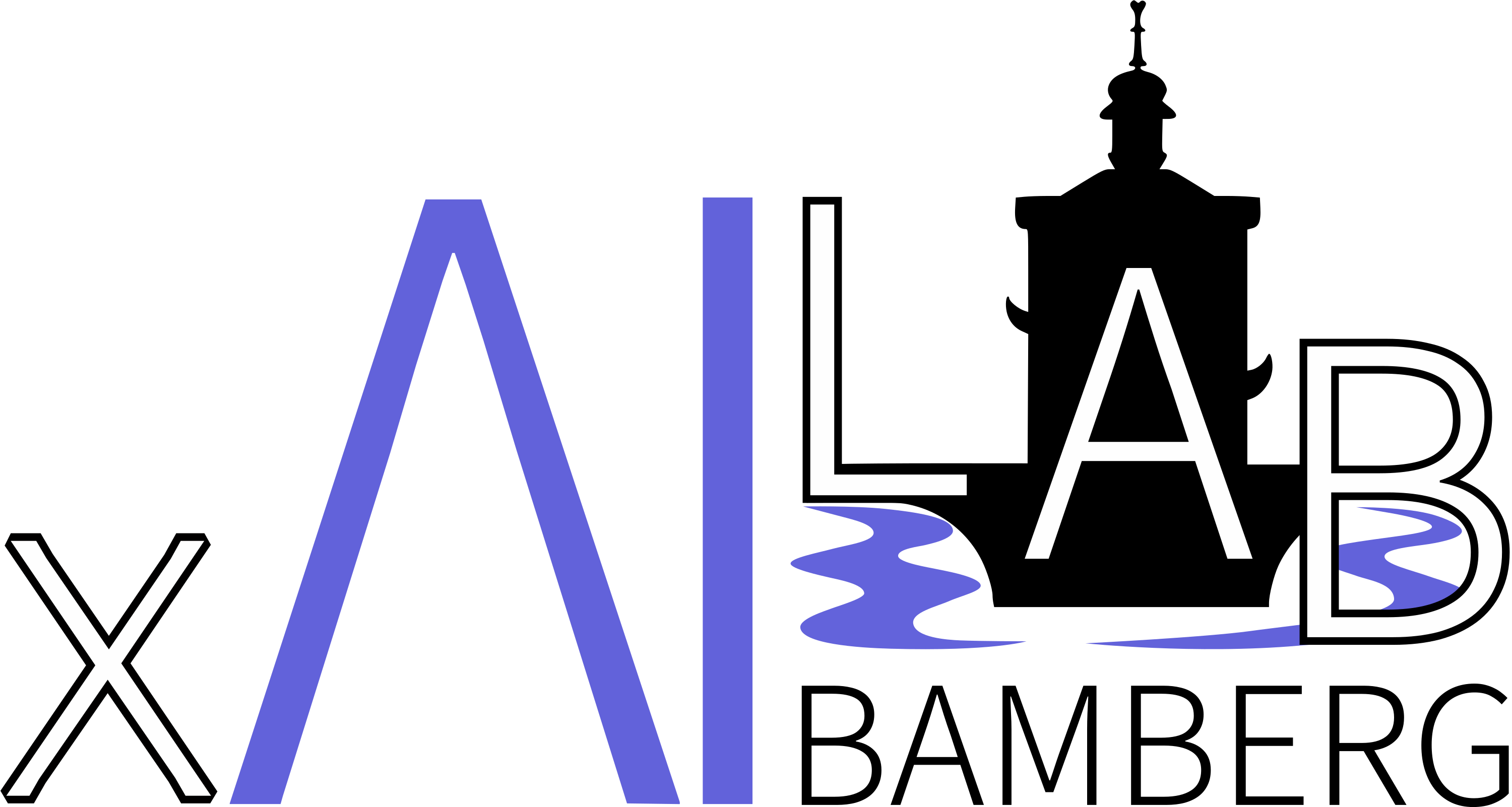}}{%
  \fbox{\parbox[c][7mm][c]{30mm}{\centering\footnotesize\color{cardmuted} xAILab logo}}}}}

\newcommand{\cardlink}[2]{%
  \textbf{#1:} & \href{#2}{\nolinkurl{#2}}\\[1.5pt]}

\begin{document}

\title{SurgJev: System One Surgical VQA Model with Intermediate-Layer Ensembling}
\titlerunning{SurgJev}

\author{Shyam Nandan Rai \and Francesco Di Salvo \and Sebastian Doerrich \and
Marco Lents \and Hanh Huyen My Nguyen \and Christian Ledig}
\authorrunning{Rai et al.}
\institute{xAILab Bamberg, University of Bamberg, Bamberg, Germany}

\maketitle

\begin{titlecard}
\color{cardink}
\setlength{\parindent}{0pt}

{\raggedright\hyphenpenalty=10000\exhyphenpenalty=10000
 \Large\bfseries\boldmath
 SurgJev: System One Surgical VQA Model\\
 with Intermediate-Layer Ensembling\par}

\vspace{4mm}

{\raggedright\normalsize\bfseries
 Shyam Nandan Rai$^{*}$, Francesco Di Salvo$^{*}$, Sebastian Doerrich, Marco Lents, Hanh Huyen My Nguyen, Christian Ledig\par}

\vspace{2.5mm}

{\raggedright\small xAILab Bamberg, University of Bamberg, Bamberg, Germany\par}
{\raggedright\footnotesize\color{cardmuted}$^{*}$Contributed equally\par}

\vspace{3.5mm}
{\color{cardrule}\hrule height 0.5pt}
\vspace{3.5mm}

\begin{abstract}
Vision-language models (VLMs) enable question answering about surgical scenes, from the instruments and tissue in view to the current phase and action. Such a model must answer with low latency and reliable confidence to be used during a real-time surgical procedure. However, a VLM decodes its answer autoregressively, so its latency grows with the length of the answer. Moreover, the probability it reports refers to the next token prediction, not the decision. Decision-native models instead write the candidate answers into the prompt and score them in a single forward pass, which removes decoding and returns a distribution over the candidates. Existing decision-native models read this decision from a single layer. On EndoVis18, at least one intermediate layer answers correctly for $61\%$ of the questions that the final layer answers incorrectly. We therefore introduce SurgJev, a decision-native VLM for surgical visual question answering that ensembles intermediate decision heads of the backbone. SurgJev has two variants, SurgJev-Small and SurgJev-Large, that combine head scores with one learned weight per intermediate head, adding only $5$ and $7$ parameters, respectively. Across five benchmarks, SurgJev outperforms seven fine-tuned VLMs by $4.91$ to $7.06$ points in mean balanced accuracy and lowers expected calibration error by $1.50$ to $1.82$ points. SurgJev-Small also answers $1.8\times$ faster than LLaVA-Surg, the strongest baseline, using $8.6\times$ less GPU memory.

\keywords{Vision-Language Models \and System One models \and Visual Question Answering}
\end{abstract}

\vspace{3.5mm}
{\color{cardrule}\hrule height 0.5pt}
\vspace{3.5mm}

\begin{minipage}[c]{0.68\linewidth}
{\small
\begin{tabular}{@{}l@{\hspace{1.2em}}>{\raggedright\arraybackslash}p{\dimexpr\linewidth-9em\relax}@{}}
\cardlink{Project page}{https://shyam671.github.io/SurgJev/}
\end{tabular}\par}
\end{minipage}\hfill
\begin{minipage}[c]{0.3\linewidth}
\raggedleft\cardlogo
\end{minipage}

\end{titlecard}

\section{Introduction}

Vision-language models (VLMs) answer questions about medical images by conditioning a large language model on the visual tokens of a pretrained image encoder~\cite{li2023llava,tu2024towards,sellergren2025medgemma,sellergren2026medgemma}. The language model then generates the answer as free text. Each task is posed as a natural-language question about the image, such as its imaging modality, the visible organ, or the presence of an abnormality. Consequently, one model covers all of these tasks without a task-specific classification layer. Surgical visual question answering (VQA) applies this formulation to intraoperative scenes, in which instruments act on tissue during a procedure.  \newline

Its tasks range from recognizing and localizing instruments and tissue to identifying the current phase, step, action, or instrument-verb-target triplet~\cite{seenivasan2022surgical,zeng2025surgvlm}. In training, a surgical VQA model can answer trainees' questions about recorded procedures, since expert surgeons have limited time~\cite{seenivasan2022surgical,wang2025surgicallvlm,li2024llava}. In the operating room, questions about the current phase track the progress of a procedure, which can inform the estimated remaining duration~\cite{twinanda2019rsdnet}. Two properties determine whether surgical VQA can be used during a procedure: low latency and reliable confidence. Recent surgical VQA models are generative VLMs~\cite{li2024llava,wang2025surgicallvlm,zeng2025surgvlm}, which decode the answer one token at a time. Consequently, their latency grows with the answer length. For instance, Qwen3.5-4B takes \SI{36.4}{\milli\second} per token, so a $1{,}024$-token reasoning answer takes \SI{37.3}{\second}~\cite{zhang2026medjev}. Furthermore, the answer must be parsed from free text, and an answer that matches none of the candidates counts as an error~\cite{zhang2026medjev}. Reliable confidence requires a
reported probability that tracks how often the model is correct, so that uncertain cases can be deferred to the surgeon~\cite{yang2026value}. A generative VLM can report its confidence in words~\cite{tian2023just}, as the probability of its answer tokens~\cite{bentegeac2025token}, or by scoring each candidate with its likelihood, at one forward pass per candidate~\cite{tommasino2026pathjev}. In medical VQA, these confidences are often poorly calibrated~\cite{du2025confidence,byun2026overconfidence,sharifdeen2026mvcbench}.

\emph{Decision-native} models, also called System One models, are designed for both properties. The question and the candidate set are written into the input, and a decision head returns a normalized distribution over the candidates in a single forward pass. The candidate set is supplied at run time, whereas a classifier fixes its classes in its output layer. Jev introduced this interface~\cite{almeida2026jev}, and it has since been adapted to medical imaging, \emph{e.g.}, MedJev~\cite{zhang2026medjev}, OmniMed-Jev~\cite{tang2026omnimed}, and PathJev~\cite{tommasino2026pathjev}. Removing autoregressive decoding yields most of the speedup of these models over generative VLMs~\cite{zhang2026medjev}. Moreover, with the same backbone and training data, the decision head lowers calibration error by up to an order of magnitude over a generative baseline~\cite{tang2026omnimed}. MedJev further removes the upper language layers and the vocabulary projection, which together account for \SI{20}{\percent} of its parameters~\cite{zhang2026medjev}. This design follows evidence that many of the deepest layers of a large language model can be removed with limited loss in performance~\cite{men2025shortgpt,gromov2025unreasonable}. Early-exit methods exploit the same redundancy and stop computation at an intermediate layer for each input~\cite{schuster2022confident,elhoushi2024layerskip}. In both cases, intermediate layers are used to reduce computation rather than to improve the decision.

Accordingly, decision-native models score the candidates from a single layer, either an intermediate layer~\cite{zhang2026medjev} or the last one~\cite{tommasino2026pathjev,qin2026mjev}. Intermediate layers often correctly classify samples that the final layer misclassifies~\cite{uselis2025intermediate,disalvo2026vertical}. On EndoVis18~\cite{seenivasan2022surgical}, we observe that for $61$\% of questions the final head answers incorrectly, at least one intermediate head answers correctly. No single layer corrects more than $40$\% of these errors, so selecting a better layer recovers only part of this gain. Moreover, averaging the predictions of several models tends to reduce overconfidence~\cite{lakshminarayanan2017simple}, which suggests that combining the heads of various layers may also improve calibration.

\begin{figure}[h]
  \centering
  \includegraphics[width=0.9\linewidth]{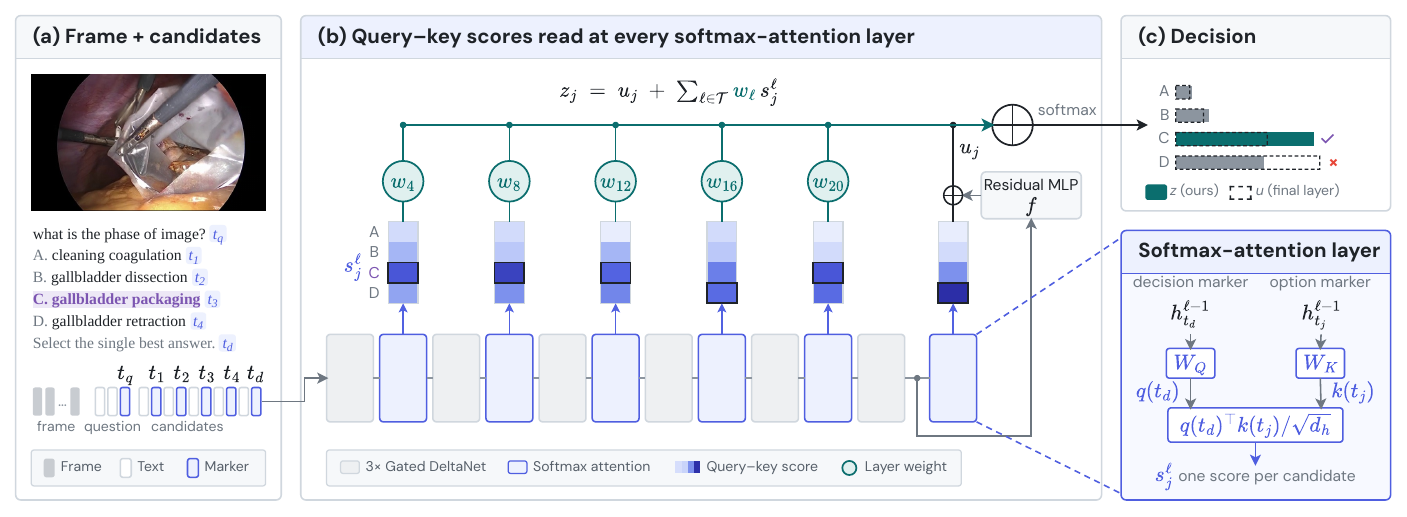}
\caption{\textbf{SurgJev.} (a) We append a question marker at $t_q$, an option marker at $t_j$ after each candidate $c_j$, and a decision marker at $t_d$. (b) Each softmax-attention layer $\ell$ scores $c_j$ by the query--key logit from $t_d$ to $t_j$, averaged over heads (inset). These scores require no additional forward pass. The final-layer head adds a residual MLP $f$ on $h^{N-1}$ to obtain $u_j$. SurgJev adds the intermediate scores with learned weights $w_\ell$ to obtain $z_j$. (c) A softmax over $z_j$ yields the prediction. In this example, the intermediate layers correct the error of the final-layer head.}
\label{fig:pull_figure}
\end{figure}

To exploit these intermediate predictions, we introduce SurgJev (Figure~\ref{fig:pull_figure}), a decision-native VLM that attaches a decision head to each full-attention layer of the Qwen3.5 backbone. The intermediate heads need no extra parameters, and SurgJev combines their scores with those of the final head with one learned scalar weight each, \emph{i.e.}, only $5$ to $7$ parameters. We train the final-layer head and the weighted prediction jointly, each with a cross-entropy loss. All heads read hidden states from the same forward pass, so SurgJev keeps the single forward pass of decision-native models. We evaluate SurgJev with two backbone sizes on five benchmarks. Relative to the strongest of seven fine-tuned generative VLMs on each metric, it improves the mean balanced accuracy by $4.91$ to $7.06$ points and lowers the mean expected calibration error (ECE) by $1.50$ to $1.82$ points. Moreover, the smaller SurgJev outperforms LLaVA-Surg, the strongest baseline, while answering $1.8\times$ faster with $8.6\times$ less GPU memory.  In summary, our contributions are:

\begin{itemize}
    \item We introduce decision-native modeling to surgical VQA, which scores a candidate set supplied at runtime in a single forward pass.
    \item We show that, for $61\%$ of the final head's errors, at least one intermediate head is correct, whereas no single head corrects more than $40\%$.
    \item We introduce SurgJev, an ensemble of decision heads at the full-attention layers that adds only $5$ to $7$ parameters and keeps a single forward pass.
    \item We show on five benchmarks that SurgJev outperforms seven fine-tuned generative VLMs in mean accuracy, balanced accuracy, and ECE, including generative Qwen3.5 on the same backbone by up to $11.09$ balanced-accuracy points.
\end{itemize}

\section{Preliminaries}

\subsubsection{Problem setting}
Conventional VQA datasets consist of triplets $(I, Q, A)$, where $I$ is an image, $Q$ is a question about the image, and $A$ is its answer. A generative VLM learns to generate $A$ from $I$ and $Q$. In contrast, a decision-native model receives each image-question pair together with a candidate set $\mathcal{C} = \{c_1, \dots, c_K\}$, and predicts the index $y \in \{1, \dots, K\}$ of the correct candidate~\cite{almeida2026jev,zhang2026medjev}. We convert surgical VQA datasets to this format by using all distinct answers in a dataset as candidates for every question regardless of its type, so $K$ depends on the dataset. Following MedJev~\cite{zhang2026medjev}, we add three special tokens to the input: a question marker (\texttt{<|surgjev\_question\_end|>}) after $Q$, an option marker (\texttt{<|surgjev\_option\_end|>}) after each candidate $c_j$, and a decision marker (\texttt{<|surgjev\_decide|>}) at the end of the input. For $j \in \{1, \dots, K\}$, we denote by $t_j$ the position of the option marker after $c_j$, and by $t_d$ the position of the decision marker. Figure~\ref{fig:system1_vqa} shows a complete example input.

\subsubsection{Architecture}
We build on Qwen3.5~\cite{qwen35blog}, a VLM with a vision encoder and a language decoder. The vision encoder maps $I$ to a sequence of visual tokens, and a tokenizer maps the text input to text tokens. The visual tokens are inserted into the text token sequence, and the combined sequence is fed to the language decoder. The decoder has $N$ layers, and we denote by $h^{\ell}_t$ the hidden state at
position $t$ after layer $\ell$. Every fourth layer is a gated softmax-attention layer, and the remaining
layers are Gated DeltaNet linear-attention layers~\cite{yang2025gated}. We denote by $\mathcal{F} = \{4, 8, \dots, N\}$ the softmax-attention layers, with $N = 24$ and $|\mathcal{F}| = 6$ for Qwen3.5-0.8B, and $N = 32$ and $|\mathcal{F}| = 8$ for Qwen3.5-4B. Only these layers compute an explicit query--key score between every pair of positions. At inference, a vocabulary projection maps the last hidden state to next-token logits, and the model generates its answer autoregressively, one token at a time.

\section{SurgJev}
We present SurgJev, a decision-native VLM for surgical VQA built on Qwen3.5~\cite{qwen35blog}. SurgJev replaces the vocabulary projection with a decision head, which scores each candidate from the hidden states at the marker positions. A softmax over the scores yields a distribution over the candidates, and the highest-scoring candidate is the prediction. We first describe the decision head of MedJev~\cite{zhang2026medjev}, which we adopt, and then the combination of its scores with those of the intermediate softmax-attention layers.

\subsection{Decision head}

The decision head reads the hidden states at the option markers $t_j$, one after each candidate $c_j$, and at the decision marker $t_d$ at the end of the input. Since each position attends only to earlier positions, the hidden state at $t_j$ summarizes the input up to candidate $c_j$, and the hidden state at $t_d$ summarizes the whole input. For a softmax-attention layer $\ell \in \mathcal{F}$, we define the score of candidate $c_j$ as the attention logit from $t_d$ to $t_j$, averaged over the $H$ attention heads of that layer:
\begin{equation}
  s^{\ell}_j = \frac{1}{H\sqrt{d_h}} \sum_{a=1}^{H}
  \big\langle q_a(t_d),\, k_a(t_j) \big\rangle,
  \label{eq:attn-score}
\end{equation}
where $q_a(t)$ and $k_a(t)$ are the query and key of head $a$ at position $t$, computed by layer $\ell$ from $h^{\ell-1}_t$, and $d_h$ is the head dimension. Thus, $s^{\ell}_j$ is the logit with which the decision marker would attend to the marker of $c_j$ in layer $\ell$. Since it is taken before the attention softmax, it is not normalized against the other candidates or the remaining tokens.

\subsection{Final-layer readout}
Following MedJev~\cite{zhang2026medjev}, we score the candidates with the last layer $N$, $s^N_j$. By Eq.~\eqref{eq:attn-score}, $s^N_j$ depends only on the query at $t_d$ and the keys at $t_j$, which layer $N$ computes from $h^{N-1}$. We therefore keep only the query and key projections of layer $N$, with their normalizations and rotary position embeddings, and remove the rest of layer $N$ and the vocabulary projection. For each head, the readout computes
\begin{equation}
  q(t) = R_t\, W_Q\, h^{N-1}_t, \qquad k(t) = R_t\, W_K\, h^{N-1}_t,
  \label{eq:readout}
\end{equation}
where $W_Q$ and $W_K$ are the query and key projections of layer $N$, and $R_t$ is the rotary position embedding at position $t$. We omit the RMSNorms before and after the projections for readability. Inserting $q(t_d)$ and $k(t_j)$ into Eq.~\eqref{eq:attn-score} yields $s^N_j$. In addition, following MedJev~\cite{zhang2026medjev}, the final-layer head adds a residual MLP $f$ to the readout score:
\begin{equation}
  u_j = s^N_j + f\big([\,h_{t_d};\, h_{t_j};\, h_{t_d} \odot h_{t_j}\,]\big),
  \label{eq:final-head}
\end{equation}
where $h = h^{N-1}$, $[\,\cdot\,;\,\cdot\,]$ denotes concatenation, $\odot$ the element-wise product, and $f$ is shared across candidates, with its output layer initialized to zero. Without the vocabulary projection, the model outputs only the scores $u_1, \dots, u_K$ and can no longer generate free text. Since these scores use only the positions $t_d$ and $t_1, \dots, t_K$, we compute the readout and $f$ at these $K+1$ positions alone. MedJev additionally removes several layers just below layer $N$ to reduce latency, and applies the readout to the hidden states of the last layer it keeps. In contrast, we keep all layers below $N$, since each softmax-attention layer among them yields its own score $s^{\ell}_j$ by Eq.~\eqref{eq:attn-score}. We next combine these intermediate scores with $u_j$.

\subsection{Intermediate-layer aggregation}
Decision heads at intermediate softmax-attention layers often correctly answer the questions that the final-layer head answers incorrectly. On EndoVis18, a single decision head at an intermediate softmax-attention layer corrects up to $40\%$ of the errors of the final-layer head, and $61\%$ are corrected by at least one of these heads  (Section~\ref{sec:ablation_studies}). Notably, every layer in $\mathcal{F}$ already computes queries and keys during the forward pass, so its score $s^{\ell}_j$ in Eq.~\eqref{eq:attn-score} \emph{requires no additional pass and no extra parameters}.  SurgJev adds the scores of the intermediate softmax-attention layers $\mathcal{T} = \mathcal{F} \setminus \{N\}$ to $u_j$, with one learned scalar weight per layer:
\begin{equation}
  z_j = u_j + \sum_{\ell \in \mathcal{T}} w_{\ell}\, s^{\ell}_j .
  \label{eq:score}
\end{equation}
The final-layer head keeps a fixed weight of one, so the aggregation adds only $|\mathcal{T}|$ parameters to it, \emph{i.e.}, $5$ for Qwen3.5-0.8B and $7$ for Qwen3.5-4B. The prediction is the candidate with the highest $z_j$. We train SurgJev with a class-weighted cross-entropy loss on the softmax of $z$, plus the same loss on the softmax of $u$, which keeps the final-layer head accurate on its own.

\section{Results}

\subsection{Experimental setup}

\subsubsection{Implementation details} We build SurgJev-Small and SurgJev-Large on Qwen3.5-0.8B and Qwen3.5-4B, respectively. In the vision encoder, we apply LoRA~\cite{hu2022lora} only to the patch merger and keep all other encoder weights frozen. In the language decoder, we apply LoRA (rank $r=16$, scaling $\alpha=32$) to the attention and linear-attention layers. We optimize a class-weighted cross-entropy loss using AdamW with a learning rate of $10^{-4}$, a weight decay of $0.01$, and cosine decay to zero. We train for two epochs with a batch size of $32$ and at most $128$ visual tokens per frame. To prevent the model from exploiting positional cues, we apply a random permutation to the candidate options each time a question is sampled during training.

\subsubsection{Baselines} We compare our method against seven VLMs from three families, all fine-tuned on the same training data. \emph{Surgical VLMs} comprise LLaVA-Surg~\cite{li2024llava}, pretrained on $90{,}000$ surgical video instructions, and Surgical-LVLM~\cite{wang2025surgicallvlm}, which adapts a pretrained VLM to surgical scenes with visual-perception LoRA blocks. \emph{Medical VLMs} comprise LLaVA-Med~\cite{li2023llava}, HuatuoGPT-Vision~\cite{chen2024towards}, MedGemma~\cite{sellergren2025medgemma} and Lingshu~\cite{xu2026lingshu}, which are pretrained on biomedical image-text data. The \emph{general VLM} is Qwen3.5~\cite{qwen35blog} at 0.8B and 4B, the backbones of SurgJev-Small and SurgJev-Large. Each shares our weights and training data, and differs only in generating the answer as text. All baselines generate free text, which we map to a candidate by exact match without case sensitivity.

\subsubsection{Datasets}
We evaluate on five surgical and endoscopic VQA datasets. EndoVis18-VQA \cite{seenivasan2022surgical} contains questions on frames of robotic nephrectomy from the EndoVis 2018 challenge. Cholec80-VQA~\cite{seenivasan2022surgical} contains questions on tool presence and surgical phase in laparoscopic cholecystectomy. Endoscapes~\cite{murali2023endoscapes} annotates the critical view of safety in laparoscopic cholecystectomy. We report both its original split and a debiased split \cite{shin2026surgcheck}, which reduces reliance on linguistic shortcuts. Kvasir-VQA~\cite{gautam2024kvasir} contains questions on gastrointestinal endoscopy images. For each question, the candidate set is the answer vocabulary of its dataset, which ranges from $K=13$ to $K=22$ classes. Table~\ref{tab:datasets} reports the number of training, validation, and test question-answer pairs, along with the number of answer classes per dataset.

\subsubsection{Metrics}
Following standard sample-size estimation~\cite{cochran1977sampling}, we keep only answer classes with at least $43$ test samples, which bounds the $95\%$ confidence interval of each per-class recall to $\pm 0.15$. We apply this filter before computing any metric. We report accuracy, balanced accuracy, and expected calibration error (ECE). Balanced accuracy weights each class equally, so errors on low-frequency classes lower it even when accuracy is high. ECE~\cite{guo2017calibration} partitions the test predictions into $15$ equal-width bins by confidence, the probability of the predicted candidate. It then averages the absolute gap between accuracy and mean confidence in each bin, weighted by the fraction of predictions in the bin. For generative baselines, we take the product of the softmax probabilities of all the generated tokens as confidence. We report each metric in percent, together with its unweighted mean over the five benchmarks.

\subsection{VQA capabilities}

We compare SurgJev with seven generative VLMs fine-tuned on the same training data. We report two sizes of our model. SurgJev-Small builds on Qwen3.5-0.8B, while SurgJev-Large builds on Qwen3.5-4B. SurgJev scores the candidate set in one forward pass, whereas each baseline generates free text that we map to a candidate. Each generative Qwen3.5 baseline shares the backbone and training data of the SurgJev model of its size, so each pair isolates the answer interface.

\subsubsection{Results}
SurgJev reaches the best mean accuracy, balanced accuracy, and ECE in Table~\ref{tab:main}. Relative to the best baseline on each mean metric, SurgJev-Large improves balanced accuracy by $7.06$ points and lowers ECE by $1.50$ points. SurgJev-Small improves balanced accuracy by $4.91$ points and lowers ECE by $1.82$ points. Notably, the gains concentrate on low-frequency classes. The mean balanced accuracy of every baseline is $5.0-9.3$ points below its mean accuracy, whereas the two metrics differ by less than $0.5$ points for both SurgJev models. EndoVis18 shows the largest gains, where SurgJev-Small improves balanced accuracy by $19.32$ points and lowers ECE by $7.44$ points.
With the same backbone and training data, SurgJev-Small and SurgJev-Large outperform generative Qwen3.5 by $3.33$ and $3.26$ points in mean accuracy and $11.09$ and $9.45$ points in mean balanced accuracy, and lower mean ECE by $2.10$ and $2.93$ points. These comparisons isolate the answer interface, since each pair differs only in scoring the candidate set instead of generating text. Notably, LLaVA-Surg reaches a higher accuracy on both Endoscapes splits and on Kvasir, by at most 1.40 points. However, SurgJev-Large reaches a higher balanced accuracy on all three, by up to 4.27 points, which indicates that SurgJev spreads its correct answers more evenly across answer classes. A dedicated evaluation of their inference efficiency is reported in Section~\ref{sec:ablation_studies}.

\begin{table*}[t]
\centering
\caption{Classification results of fine-tuned vision--language models and SurgJev on five surgical and endoscopic benchmarks. \#P is the number of model parameters in billions. Endoscapes-D is the debiased split of Endoscapes. Each benchmark reports accuracy (ACC), balanced accuracy (BACC), and expected calibration error (ECE), all in \%. Mean is the average over the five benchmarks. Best value per column in bold and second best underlined (highest ACC and BACC, lowest ECE).}
\label{tab:main}
\tiny
\setlength{\tabcolsep}{2pt}
\resizebox{\textwidth}{!}{%
\begin{tabular}{l c *{5}{ccc<{}}>{\columncolor{meanbg}}c >{\columncolor{meanbg}}c >{\columncolor{meanbg}}c}
\toprule
\multirow{2}{*}{Model} & \multirow{2}{*}{\#P} & \multicolumn{3}{c}{EndoVis18} & \multicolumn{3}{c}{Endoscapes} & \multicolumn{3}{c}{Endoscapes-D} & \multicolumn{3}{c}{Kvasir} & \multicolumn{3}{c}{Cholec80} & \multicolumn{3}{c}{\cellcolor{meanbg}Mean} \\
\cmidrule(lr){3-5} \cmidrule(lr){6-8} \cmidrule(lr){9-11} \cmidrule(lr){12-14} \cmidrule(lr){15-17} \cmidrule(lr){18-20}
 & (B) & ACC & BACC & ECE & ACC & BACC & ECE & ACC & BACC & ECE & ACC & BACC & ECE & ACC & BACC & ECE & ACC & BACC & ECE \\
\midrule
Qwen3.5-0.8B & 0.8 & 55.71 & 44.32 & 12.90 & 76.80 & 81.96 & 5.93 & 74.24 & 75.28 & 5.51 & 92.62 & 91.51 & \underline{1.00 }& 87.88 & 54.85 & 1.45 & 77.45 & 69.58 & 5.36 \\
Qwen3.5-4B & 4.5 & 57.90 & 43.45 & 17.91 & 77.38 & 84.99 & 5.89 & 76.53 & 81.68 & 6.16 & 94.36 & 93.76 & 1.49 & 89.54 & 62.97 & \underline{1.12} & 79.14 & 73.37 & 6.51 \\
Surgical-LVLM & 9.7 & 55.71 & 39.31 & 15.01 & 77.65 & 83.53 & 4.79 & 76.30 & 79.40 & 4.73 & 94.57 & 93.73 & 2.00 & 88.08 & 58.40 & 1.60 & 78.46 & 70.87 & 5.63 \\
Lingshu & 8.3 & 55.93 & 40.68 & 12.98 & 75.49 & 80.34 & 7.09 & 73.52 & 73.47 & 4.76 & 93.39 & 92.68 & 1.17 & 86.62 & 51.16 & 1.46 & 76.99 & 67.67 & 5.49 \\
LLaVA-Med & 7.6 & 53.64 & 41.36 & 12.58 & 76.48 & 78.69 & 7.31 & 75.90 & 76.99 & 6.79 & 93.31 & 92.65 & 1.46 & 88.85 & 59.34 & 2.05 & 77.64 & 69.81 & 6.04 \\
HuatuoGPT & 7.9 & 54.30 & 39.15 & 13.26 & 76.35 & 81.11 & 5.76 & 75.99 & 79.44 & 5.84 & 94.07 & 93.56 & 1.54 & 87.94 & 51.93 & 1.48 & 77.73 & 69.04 & 5.58 \\
MedGemma & 4.3 & 55.86 & 42.63 & 13.07 & 75.27 & 77.17 & 4.70 & 72.71 & 68.39 & 5.31 & 93.61 & 93.07 & 1.14 & 87.82 & 57.54 & 1.17 & 77.05 & 67.76 & 5.08 \\
LLaVA-Surg & 7.6 & 58.98 & 44.52 & 18.54 & \textbf{79.32} & 84.12 & \underline{4.39} & \textbf{79.14} & \underline{82.21} & 4.94 & \textbf{94.98} & 94.31 & 1.15 & \underline{91.22} & 73.66 & \textbf{1.06} & 80.73 & 75.76 & 6.02 \\
\midrule
SurgJev-Small & 0.8 & \textbf{68.88} & \textbf{63.84} & \textbf{5.14} & 75.99 & \underline{85.31} & 5.18 & 74.06 & 82.02 & \underline{3.66} & 94.51 & \underline{95.28} & \textbf{0.79} & 90.44 & \underline{76.91} & 1.54 & \underline{80.78} & \underline{80.67} & \textbf{3.26} \\
SurgJev-Large & 4.4 & \underline{67.54} & \underline{62.67} & \underline{8.84} & \underline{78.06} & \textbf{88.39} & \textbf{3.22} & \underline{77.74} & \textbf{84.68} & \textbf{2.92} & \underline{94.73} & \textbf{95.50} & 1.11 & \textbf{93.94} & \textbf{82.85} & 1.79 & \textbf{82.40} & \textbf{82.82} & \underline{3.58} \\
\bottomrule
\end{tabular}
}
\end{table*}

\subsection{Ablation studies}
\label{sec:ablation_studies}

\subsubsection{Depth of the decision head}
\begin{figure}[t]
    \centering
    \includegraphics[width=0.9\linewidth]{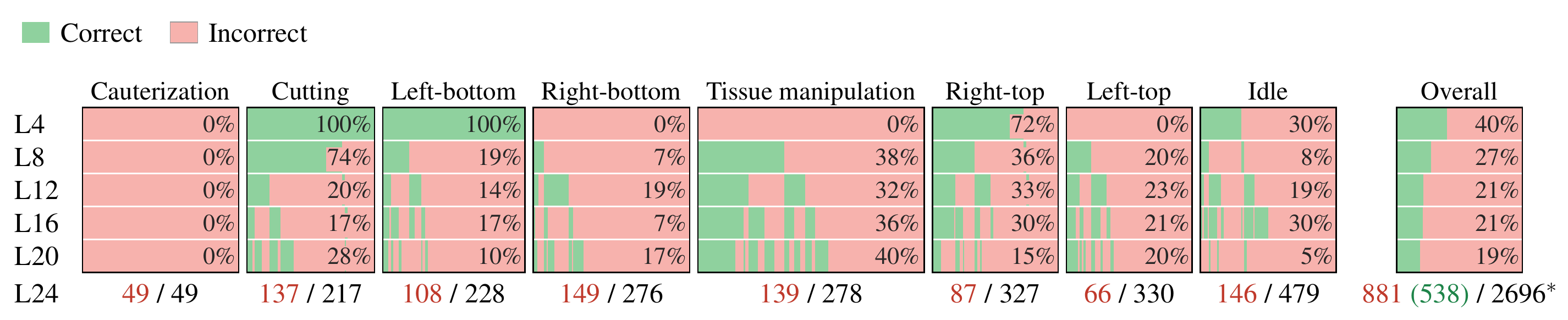}
\caption{Test questions that layer 24 (L24) answers incorrectly on EndoVis18, and whether earlier layers answer them correctly. Columns are L24 errors, while rows are single decision heads at full-attention layers (\swatch{figfix}~correct, \swatch{figbad}~incorrect). Panels are classes from rare to frequent, omitting classes without L24 errors. Percentages give the share of L24 errors each layer answers correctly. Below each panel: \textcolor{figbadtxt}{L24 errors} / test support. Overall aggregates all classes; \textcolor{figfixtxt}{(green)} counts L24 errors that at least one layer answers correctly, and the total$^*$ includes the omitted classes.}
    \label{fig:depth_ablation}
\end{figure}

We first test whether intermediate layers correctly answer the questions that the final layer answers incorrectly. We train a single decision head at each full-attention layer of Qwen3.5-0.8B (L4 to L24, every four layers) on EndoVis18 for one epoch, with the decoder truncated after that layer. Figure~\ref{fig:depth_ablation} shows, for each of the $881$ errors of the final layer (L24), which earlier layers answer the question correctly. No single earlier layer answers more than $40\%$ of these questions correctly. However, at least one earlier layer answers $61\%$ of them correctly, since the layers answer partly different subsets. L12, L16 and L20 also reach a higher balanced accuracy than L24 ($62.13-63.64$ against $60.84$). The share of corrected errors depends on the answer class: L8 answers $74\%$ of the L24 errors on Cutting correctly, whereas no layer answers any Cauterization question correctly. Moreover, L4 answers all L24 errors on some classes correctly and none on others, which suggests a bias toward a few classes. Overall, intermediate layers and the final layer make partly complementary errors, which motivates combining their heads.

\subsubsection{Efficiency}
Figure~\ref{fig:efficiency} compares the inference cost of SurgJev-Small with that of the three strongest generative baselines in Table~\ref{tab:main}, with the KV cache disabled. SurgJev-Small answers a question in $39.0$\,ms with $1.65$\,GiB of GPU memory, $1.8\times$ faster and with $8.6\times$ less memory than LLaVA-Surg, the baseline with the highest mean BACC.
SurgJev decodes no tokens, so its cost does not depend on the KV cache. With the cache enabled for the baselines, SurgJev-Small remains $1.6\times$ faster than LLaVA-Surg, and peak memory is largely unchanged.
Part of this gap comes from model size: SurgJev-Small has $0.8$B parameters against $7.6$B for LLaVA-Surg, yet reaches a higher mean BACC ($80.67$ vs.\ $75.76$) and a lower mean ECE ($3.26$ vs.\ $6.02$). Notably, MedJev reports a larger speedup over the original Qwen3.5-4B (\emph{i.e.}, $6.04\times$), which answers in free text, and attributes it to removing the decoding loop~\cite{zhang2026medjev}. In contrast, the candidate set of a VQA question is known in advance, so we fine-tune every baseline to answer in $2{-}4$ tokens. Thus, decoding accounts for a substantially smaller share of latency in our setting than in free-text answering.

\subsubsection{Comparison with decision-native models}
\begin{figure}
    \centering
    \includegraphics[width=0.9\linewidth]{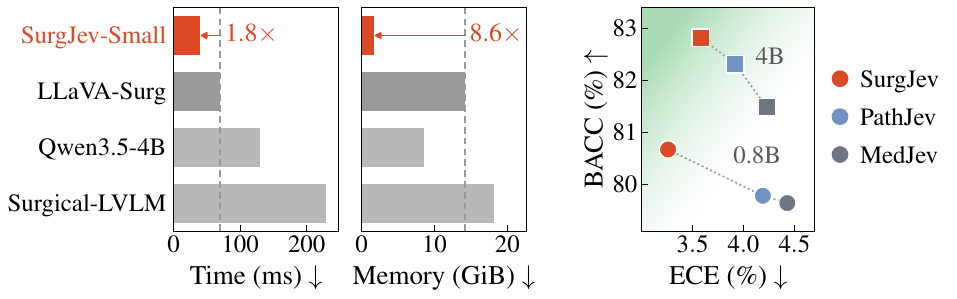}
\caption{\textbf{Left and middle}: wall time per question and peak GPU memory reserved for SurgJev-Small and the three baselines with the highest mean BACC in Table~\ref{tab:main}, on 200 questions.
We measure on one NVIDIA H100 NVL with \texttt{bf16} weights and batch size~1.
The dashed line marks LLaVA-Surg (\emph{i.e.}, the best baseline), and the red number denotes its ratio to SurgJev-Small. \textbf{Right}: mean BACC against mean ECE over the five benchmarks for SurgJev, PathJev, and MedJev, utilizing the same Qwen3.5 backbones. Dotted lines join the three methods at each backbone size, and the green shading deepens towards lower ECE and higher BACC (\emph{i.e.}, ideal region).}
    \label{fig:efficiency}
\end{figure}

Figure~\ref{fig:efficiency} (right) compares SurgJev with two decision-native models, MedJev~\cite{zhang2026medjev} and PathJev~\cite{tommasino2026pathjev}, re-implemented on the same Qwen3.5 backbones and training data. MedJev scores each candidate with a query-key head and a residual MLP on the hidden states of the candidate markers. MedJev also truncates the language model to reduce latency, keeping $23$ of the $32$ layers of Qwen3.5-4B. Since efficiency is not the focus of this comparison, we place its head at the final layer instead. PathJev sums a per-candidate score, a query-key interaction, and a set-attention term over the candidates of a question, also at the final layer. Notably, SurgJev adopts the head of MedJev, but applies it at every full-attention layer and combines the per-layer scores with learned scalar weights. SurgJev reaches the highest mean BACC and the lowest mean ECE at both backbone sizes. Relative to MedJev, it improves BACC by $1.03$ and $1.34$ points at 0.8B and 4B, and lowers ECE by $1.17$ and $0.65$ points. Relative to PathJev, it improves BACC by $0.89$ and $0.51$ points, and lowers ECE by $0.93$ and $0.34$ points. These results suggest that intermediate layers carry decision evidence that a single final-layer head does not use.

\subsubsection{Combination of the heads}
\begin{figure}[h]
    \centering
    \includegraphics[width=0.8\linewidth]{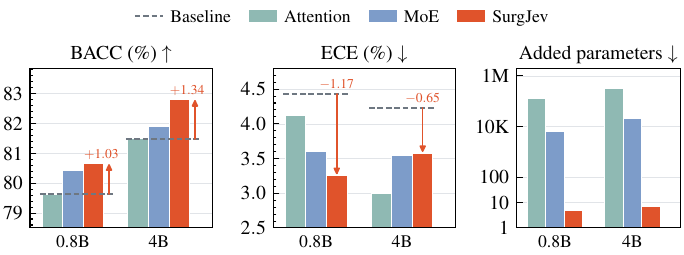}
    \caption{Combination of the layer-wise decision heads on Qwen3.5-0.8B and Qwen3.5-4B. \textbf{Left and middle}: mean balanced accuracy and ECE over five datasets. Dashed lines mark the baseline, a single decision head at the
    final layer, and arrows give the gap of SurgJev to it. The y-axes do not start at zero. \textbf{Right}: parameters added to the baseline, on a log scale. Attention and MoE weight the heads per input, while SurgJev learns one static weight per head.}
    \label{fig:combination}
\end{figure}

We compare SurgJev with two input-dependent combinations: \textit{mixture of experts} (MoE)~\cite{jacobs1991adaptive}, where a linear gate weights the heads, and \textit{attention}, where 64-dimensional query and key projections weight them (Figure~\ref{fig:combination}). SurgJev reaches the highest balanced accuracy with both Qwen3.5-0.8B ($80.67$) and Qwen3.5-4B ($82.82$), and the lowest ECE with Qwen3.5-0.8B ($3.26$). With Qwen3.5-4B, Attention lowers ECE further ($2.99$ against $3.58$). Static weights thus give the best BACC with only $5$ and $7$ added parameters on top of the shared LoRA adapters, against $6{,}150$ and $20{,}488$ for MoE and $131{,}072$ and $327{,}680$ for Attention.

\section{Discussion}

\noindent\textbf{Limitations} \,
Our ensemble combines the heads with one scalar weight each, and the same weights apply to every question and answer class. Consequently, a head that answers one class correctly is weighted equally on all others. Weights conditioned on the question or on the candidate set may combine the heads more selectively. However, the input-dependent combinations we tested, attention and a mixture of experts, did not improve mean BACC over static weights at either backbone size. Learning such weights may require more training data than our benchmarks provide.  Finally, all heads read the same forward pass, so the ensemble still computes every layer of the backbone. A learned exit policy that stops at an intermediate head when the heads already agree could reduce this cost on easy questions, and we leave this adaptive combination to future work.

\noindent\textbf{Conclusion} \,
We introduced SurgJev, a decision-native VLM for surgical VQA. SurgJev scores the candidate answers in a single forward pass, without decoding, and combines decision heads at the full-attention layers of the backbone with learned scalar weights. Across five benchmarks, SurgJev outperforms seven fine-tuned generative VLMs in mean accuracy, balanced accuracy, and ECE. Against generative models with the same backbone and training data, SurgJev raises mean balanced accuracy by more than $9$ points. Moreover, SurgJev-Small answers $1.8\times$ faster than LLaVA-Surg, the most accurate baseline, with $8.6\times$ less GPU memory. On EndoVis18, at least one intermediate layer answers correctly $61\%$ of the questions that the final layer answers incorrectly. Consequently, combining the heads improves balanced accuracy and ECE over the single-head MedJev and over PathJev at both backbone sizes, with at most seven additional parameters. These results suggest that decision-native models can provide faster and better-calibrated answers than generative VLMs in surgical VQA.
Future work will investigate more informative signals for weighting the heads, and stopping computation at intermediate heads to further reduce latency.

\noindent\textbf{Acknowledgments} This study was funded through the Hightech Agenda Bayern (HTA) of the Free State of Bavaria, Germany.

\bibliographystyle{splncs04}
\bibliography{mybib}

@article{zhang2026medjev,
  title={MedJev: A System One Vision-Language Decision Model for Fast and Effective Medical Image Understanding},
  author={Zhang, Fan and Wu, Hao and Wu, Jinyang and Qu, Hongyu and Lian, Zheng and Yin, Dongfu and Wen, Qingsong and Heng, Pheng-Ann},
  journal={arXiv preprint arXiv:2611.20992},
  year={2026}
}

@article{tommasino2026pathjev,
  title={PathJev: Decision-native vision-language modelling for histopathology},
  author={Tommasino, Cristian and Rinaldi, Antonio M},
  journal={arXiv preprint arXiv:2610.32478},
  year={2026}
}

@article{li2023llava,
  title={Llava-med: Training a large language-and-vision assistant for biomedicine in one day},
  author={Li, Chunyuan and Wong, Cliff and Zhang, Sheng and Usuyama, Naoto and Liu, Haotian and Yang, Jianwei and Naumann, Tristan and Poon, Hoifung and Gao, Jianfeng},
  journal={Advances in neural information processing systems},
  volume={36},
  pages={28541--28564},
  year={2023}
}

@article{tu2024towards,
  title={Towards generalist biomedical AI},
  author={Tu, Tao and Azizi, Shekoofeh and Driess, Danny and Schaekermann, Mike and Amin, Mohamed and Chang, Pi-Chuan and Carroll, Andrew and Lau, Charles and Tanno, Ryutaro and Ktena, Ira and others},
  journal={Nejm Ai},
  volume={1},
  number={3},
  pages={AIoa2300138},
  year={2024},
  publisher={Massachusetts Medical Society}
}

@article{sellergren2025medgemma,
  title={Medgemma technical report},
  author={Sellergren, Andrew and Kazemzadeh, Sahar and Jaroensri, Tiam and Kiraly, Atilla and Traverse, Madeleine and Kohlberger, Timo and Xu, Shawn and Jamil, Fayaz and Hughes, C{\'\i}an and Lau, Charles and others},
  journal={arXiv preprint arXiv:2507.05201},
  year={2025}
}

@article{sellergren2026medgemma,
  title={Medgemma 1.5 technical report},
  author={Sellergren, Andrew and Gao, Chufan and Mahvar, Fereshteh and Kohlberger, Timo and Jamil, Fayaz and Traverse, Madeleine and Tono, Alberto and Sadjad, Bashir and Yang, Lin and Lau, Charles and others},
  journal={arXiv preprint arXiv:2604.05081},
  year={2026}
}

@article{zeng2025surgvlm,
  title={Surgvlm: A large vision-language model and systematic evaluation benchmark for surgical intelligence},
  author={Zeng, Zhitao and Zhuo, Zhu and Jia, Xiaojun and Zhang, Erli and Wu, Junde and Zhang, Jiaan and Wang, Yuxuan and Low, Chang Han and Jiang, Jian and Zheng, Zilong and others},
  journal={arXiv preprint arXiv:2506.02555},
  year={2025}
}

@article{twinanda2019rsdnet,
  title={RSDNet: Learning to predict remaining surgery duration from laparoscopic videos without manual annotations},
  author={Twinanda, Andru Putra and Yengera, Gaurav and Mutter, Didier and Marescaux, Jacques and Padoy, Nicolas},
  journal={IEEE transactions on medical imaging},
  volume={38},
  number={4},
  pages={1069--1078},
  year={2018},
  publisher={IEEE}
}

@inproceedings{seenivasan2022surgical,
  title={Surgical-vqa: Visual question answering in surgical scenes using transformer},
  author={Seenivasan, Lalithkumar and Islam, Mobarakol and Krishna, Adithya K and Ren, Hongliang},
  booktitle={International Conference on Medical Image Computing and Computer-Assisted Intervention},
  pages={33--43},
  year={2022},
  organization={Springer}
}

@inproceedings{
wang2025surgicallvlm,
title={Surgical-{LVLM}: Learning to Adapt Large Vision-Language Model for Grounded Visual Question Answering in Robotic Surgery},
author={Guankun Wang and Long Bai and Wan Jun Nah and Jie Wang and Zhaoxi Zhang and Zhen Chen and Jinlin Wu and Mobarak I. Hoque and Hongbin Liu and Hongliang Ren},
booktitle={ICLR 2025 Workshop on Foundation Models in the Wild},
year={2025},
url={https://openreview.net/forum?id=U4z69U9m9t}
}

@article{li2024llava,
  title={LLaVA-Surg: Towards Multimodal Surgical Assistant via Structured Surgical Video Learning},
  author={Li, Jiajie and Skinner, Garrett and Yang, Gene and Quaranto, Brian R and Schwaitzberg, Steven D and Kim, Peter CW and Xiong, Jinjun},
  journal={arXiv preprint arXiv:2408.07981},
  year={2024}
}

@article{tang2026omnimed,
  title={OmniMed-Jev: Calibrating LVLM confidence for trustworthy medical multimodal decisions via system one},
  author={Tang, Luyao and Chen, Cheng},
  journal={arXiv preprint arXiv:2610.00381},
  year={2026}
}

@article{yang2026value,
  title={The Value of System 1 Models in Medicine},
  author={Yang, Xiufeng and Vrettos, Konstantinos and Chaaben, Zeineb Ben and Drexel, Fabian and L{\"u}bberstedt, Jannik and Moll, Johannes and Narayanan, Anirudh and Stumpf, Frederike and Bercea, Cosmin I and Wang, Jiawen and others},
  journal={arXiv preprint arXiv:2610.31315},
  year={2026}
}

@misc{almeida2026jev,
  author       = {Almeida, Diogo},
  title        = {Introducing {System One} Models \& {Jev}},
  howpublished = {TypeSafe AI Blog},
  year         = {2026},
  month        = sep,
  url          = {https://typesafe.ai/blog/introducing-system-one-models-and-jev},
  note         = {Published September 15, 2026}
}

@inproceedings{men2025shortgpt,
  title={Shortgpt: Layers in large language models are more redundant than you expect},
  author={Men, Xin and Xu, Mingyu and Zhang, Qingyu and Yuan, Qianhao and Wang, Bingning and Lin, Hongyu and Lu, Yaojie and Han, Xianpei and Chen, Weipeng},
  booktitle={Findings of the Association for Computational Linguistics: ACL 2025},
  pages={20192--20204},
  year={2025}
}

@inproceedings{gromov2025unreasonable,
  title={The unreasonable ineffectiveness of the deeper layers},
  author={Gromov, Andrey and Tirumala, Kushal and Shapourian, Hassan and Glorioso, Paolo and Roberts, Daniel A},
  booktitle={International Conference on Learning Representations},
  volume={2025},
  pages={81906--81920},
  year={2025}
}

@article{cochran1977sampling,
  title={Sampling techniques},
  author={Cochran, William G},
  journal={John Wiley \& Sons Inc},
  year={1977}
}

@article{murali2023endoscapes,
      title={The Endoscapes Dataset for Surgical Scene Segmentation, Object Detection, and Critical View of Safety Assessment: Official Splits and Benchmark},
      author={Aditya Murali and Deepak Alapatt and Pietro Mascagni and Armine Vardazaryan and Alain Garcia and Nariaki Okamoto and Guido Costamagna and Didier Mutter and Jacques Marescaux and Bernard Dallemagne and Nicolas Padoy},
      journal={arXiv preprint arXiv:2312.12429},
      year={2023},
}

@inproceedings{gautam2024kvasir,
  title={Kvasir-vqa: A text-image pair gi tract dataset},
  author={Gautam, Sushant and Stor{\aa}s, Andrea M and Midoglu, Cise and Hicks, Steven A and Thambawita, Vajira and Halvorsen, P{\aa}l and Riegler, Michael A},
  booktitle={Proceedings of the first international workshop on vision-language models for biomedical applications},
  pages={3--12},
  year={2024}
}

@inproceedings{guo2017calibration,
  title={On calibration of modern neural networks},
  author={Guo, Chuan and Pleiss, Geoff and Sun, Yu and Weinberger, Kilian Q},
  booktitle={International conference on machine learning},
  pages={1321--1330},
  year={2017},
  organization={PMLR}
}

@article{xu2026lingshu,
  title={Lingshu: Generalist foundation model for unified multimodal medical understanding and reasoning},
  author={Xu, Weiwen and Chan, Hou Pong and Li, Long and Aljunied, Mahani and Yuan, Ruifeng and Wang, Jianyu and Xiao, Chenghao and Chen, Guizhen and Liu, Chaoqun and Li, Zhaodonghui and others},
  journal={IEEE Transactions on Pattern Analysis and Machine Intelligence},
  year={2026},
  publisher={IEEE}
}

@misc{qwen35blog,
    title = {Qwen3.5: Towards Native Multimodal Agents},
    url = {https://qwen.ai/blog?id=qwen3.5},
    author = {{Qwen Team}},
    month = {February},
    year = {2026}
}

@inproceedings{chen2024towards,
  title={Towards injecting medical visual knowledge into multimodal llms at scale},
  author={Chen, Junying and Gui, Chi and Ouyang, Ruyi and Gao, Anningzhe and Chen, Shunian and Chen, Hardy and Wang, Xidong and Cai, Zhenyang and Ji, Ke and Wan, Xiang and others},
  booktitle={Proceedings of the 2024 conference on empirical methods in natural language processing},
  pages={7346--7370},
  year={2024}
}

@article{qin2026mjev,
  title={MJev-Spatial: System one spatial intelligence via native attention matching},
  author={Qin, Luozheng and Zhu, Yuhan and Zhou, Changhai and Qiao, Qian and Gao, Jun and Zhou, Yuhua and Zhang, Harry and Zeng, Xiangyu and Liu, Yuxuan and Lu, Yuxin and others},
  journal={arXiv preprint arXiv:2610.22276},
  year={2026}
}

@inproceedings{tian2023just,
  title={Just ask for calibration: Strategies for eliciting calibrated confidence scores from language models fine-tuned with human feedback},
  author={Tian, Katherine and Mitchell, Eric and Zhou, Allan and Sharma, Archit and Rafailov, Rafael and Yao, Huaxiu and Finn, Chelsea and Manning, Christopher D},
  booktitle={Proceedings of the 2023 Conference on Empirical Methods in Natural Language Processing},
  pages={5433--5442},
  year={2023}
}

@article{bentegeac2025token,
  title={Token probabilities to mitigate large language models overconfidence in answering medical questions: quantitative study},
  author={Bentegeac, Rapha{\"e}l and Le Guellec, Bastien and Kuchcinski, Gr{\'e}gory and Amouyel, Philippe and Hamroun, Aghiles},
  journal={Journal of medical Internet research},
  volume={27},
  pages={e64348},
  year={2025},
  publisher={JMIR Publications, Toronto, Canada}
}

@inproceedings{du2025confidence,
  title={Confidence Calibration for Multimodal LLMs: An Empirical Study through Medical VQA},
  author={Du, Yuetian and Wang, Yucheng and Kong, Ming and Liang, Tian and Long, Qiang and Chen, Bingdi and Zhu, Qiang},
  booktitle={International Conference on Medical Image Computing and Computer-Assisted Intervention},
  pages={89--99},
  year={2025},
  organization={Springer}
}

@inproceedings{
byun2026overconfidence,
title={Overconfidence and Calibration in Medical {VQA}: Empirical Findings and Hallucination-Aware Mitigation},
author={Ji Young Byun and Young-Jin Park and Jean-Philippe Corbeil and Asma Ben Abacha},
booktitle={Third Conference on Language Modeling},
year={2026},
url={https://openreview.net/forum?id=JH5MAXhj4v}
}

@inproceedings{sharifdeen2026mvcbench,
    title = "{MVC}-Bench: Benchmarking Calibration of Medical Vision-Language Models",
    author = "Sharifdeen, Ashshak  and
      Ahamed, Shihab Aaqil  and
      Khan, Ufaq  and
      Munir, Muhammad Akhtar  and
      Ibrahim, Sujair  and
      Ahamed, Mohamed Rafeek Mareer  and
      Xie, Yutong  and
      Razzak, Imran  and
      Khan, Muhammad Haris",
    editor = "Lee, Hung-Yi  and
      Dev, Sunipa  and
      Li, Jessy  and
      Elliott, Desmond",
    booktitle = "Findings of the {A}ssociation for {C}omputational {L}inguistics: {EMNLP} 2026",
    month = oct,
    year = "2026",
    address = "Budapest, Hungary",
    publisher = "Association for Computational Linguistics",
    url = "https://aclanthology.org/2026.findings-emnlp.1691/",
    doi = "10.18653/2026.findings-emnlp.1691",
    pages = "36128--36162",
    ISBN = "979-8-89176-462-0",
}

@article{schuster2022confident,
  title={Confident adaptive language modeling},
  author={Schuster, Tal and Fisch, Adam and Gupta, Jai and Dehghani, Mostafa and Bahri, Dara and Tran, Vinh and Tay, Yi and Metzler, Donald},
  journal={Advances in Neural Information Processing Systems},
  volume={35},
  pages={17456--17472},
  year={2022}
}

@inproceedings{elhoushi2024layerskip,
  title={Layerskip: Enabling early exit inference and self-speculative decoding},
  author={Elhoushi, Mostafa and Shrivastava, Akshat and Liskovich, Diana and Hosmer, Basil and Wasti, Bram and Lai, Liangzhen and Mahmoud, Anas and Acun, Bilge and Agarwal, Saurabh and Roman, Ahmed and others},
  booktitle={Proceedings of the 62nd Annual Meeting of the Association for Computational Linguistics (Volume 1: Long Papers)},
  pages={12622--12642},
  year={2024}
}

@inproceedings{uselis2025intermediate,
  title={Intermediate layer classifiers for ood generalization},
  author={Uselis, Arnas and Oh, Seong Joon},
  booktitle={International Conference on Learning Representations},
  volume={2025},
  pages={46059--46088},
  year={2025}
}

@article{disalvo2026vertical,
  title={Vertical Fusion: Condensing Internal Representations for Robust ViT Classification},
  author={Di Salvo, Francesco and Rai, Shyam Nandan and Damirchi, Hamed and De la Jara, Ignacio Meza and Doerrich, Sebastian and Lents, Marco and Ledig, Christian},
  journal={arXiv preprint arXiv:2607.10391},
  year={2026}
}

@article{lakshminarayanan2017simple,
  title={Simple and scalable predictive uncertainty estimation using deep ensembles},
  author={Lakshminarayanan, Balaji and Pritzel, Alexander and Blundell, Charles},
  journal={Advances in neural information processing systems},
  volume={30},
  year={2017}
}

@inproceedings{yang2025gated,
  title={Gated delta networks: Improving mamba2 with delta rule},
  author={Yang, Songlin and Kautz, Jan and Hatamizadeh, Ali},
  booktitle={International Conference on Learning Representations},
  volume={2025},
  pages={29687--29707},
  year={2025}
}

@inproceedings{
hu2022lora,
title={Lo{RA}: Low-Rank Adaptation of Large Language Models},
author={Edward J Hu and yelong shen and Phillip Wallis and Zeyuan Allen-Zhu and Yuanzhi Li and Shean Wang and Lu Wang and Weizhu Chen},
booktitle={International Conference on Learning Representations},
year={2022},
url={https://openreview.net/forum?id=nZeVKeeFYf9}
}

@article{shin2026surgcheck,
  title={SurgCheck: Do vision--language models really look at images in surgical VQA?},
  author={Shin, Jongmin and Kim, Ka Young and Cho, Eunki and Kim, Seong Tae and Oh, Namkee},
  journal={International Journal of Computer Assisted Radiology and Surgery},
  pages={1--9},
  year={2026},
  publisher={Springer}
}

@article{jacobs1991adaptive,
  title={Adaptive mixtures of local experts},
  author={Jacobs, Robert A and Jordan, Michael I and Nowlan, Steven J and Hinton, Geoffrey E},
  journal={Neural computation},
  volume={3},
  number={1},
  pages={79--87},
  year={1991},
  publisher={MIT Press}
}

\clearpage
\appendix

\renewcommand{\thefigure}{A\arabic{figure}}
\renewcommand{\thetable}{A\arabic{table}}
\setcounter{figure}{0}
\setcounter{table}{0}

\section{Dataset Construction}

We construct five closed-set surgical VQA datasets built from the annotations of the
EndoVis18-VQA, Endoscapes, Endoscapes-D, Kvasir-VQA, and Cholec80-VQA.

\subsubsection{Conversion of free-text QA annotations to closed-set QA}
We turn every source free-text QA annotations into a single-label classification task by following data filtering rules.
\begin{enumerate}
  \item \textbf{Single-label question types only.} We keep a question type only if each of its answers is
  exactly one label from a closed set. We drop free-text answers: EndoVis18 and Cholec80 repeat their
  questions in a sentence form, \eg ``bipolar forceps is located at left-top''. We drop answers
  that join several labels in Kvasir and composite answers in case of Endoscapes \eg
  ``hook, dissect, cystic\_duct''.
  \item \textbf{Question type.} We drop the category such as normal, polyps, esophagitis, ulcerative colitis,
  instrument because it gives the answer away. For example, if a question type answer is always ``no'', we drop it.
  \item \textbf{Question and answer.} In Endoscapes, we also strip the leading instruction ``You are an assistant
  with surgical expertise. Given a surgical scene, answer the question in 1-5 words.'', which asks for an
  open-ended answer.
  \item \textbf{Classes.} The classes of a dataset are the union of the answers of its kept question types.
  A label shared by several types counts once (\eg Kvasir's ``yes''/``no''). Every question is posed as a multiple-choice question over \emph{all} classes of its dataset. A model therefore chooses among 18 (EndoVis18), 22 (Endoscapes), 19 (Kvasir) or 13
  (Cholec80) options.
\end{enumerate}

\begin{figure}
        \centering
        \includegraphics[width=0.99\linewidth]{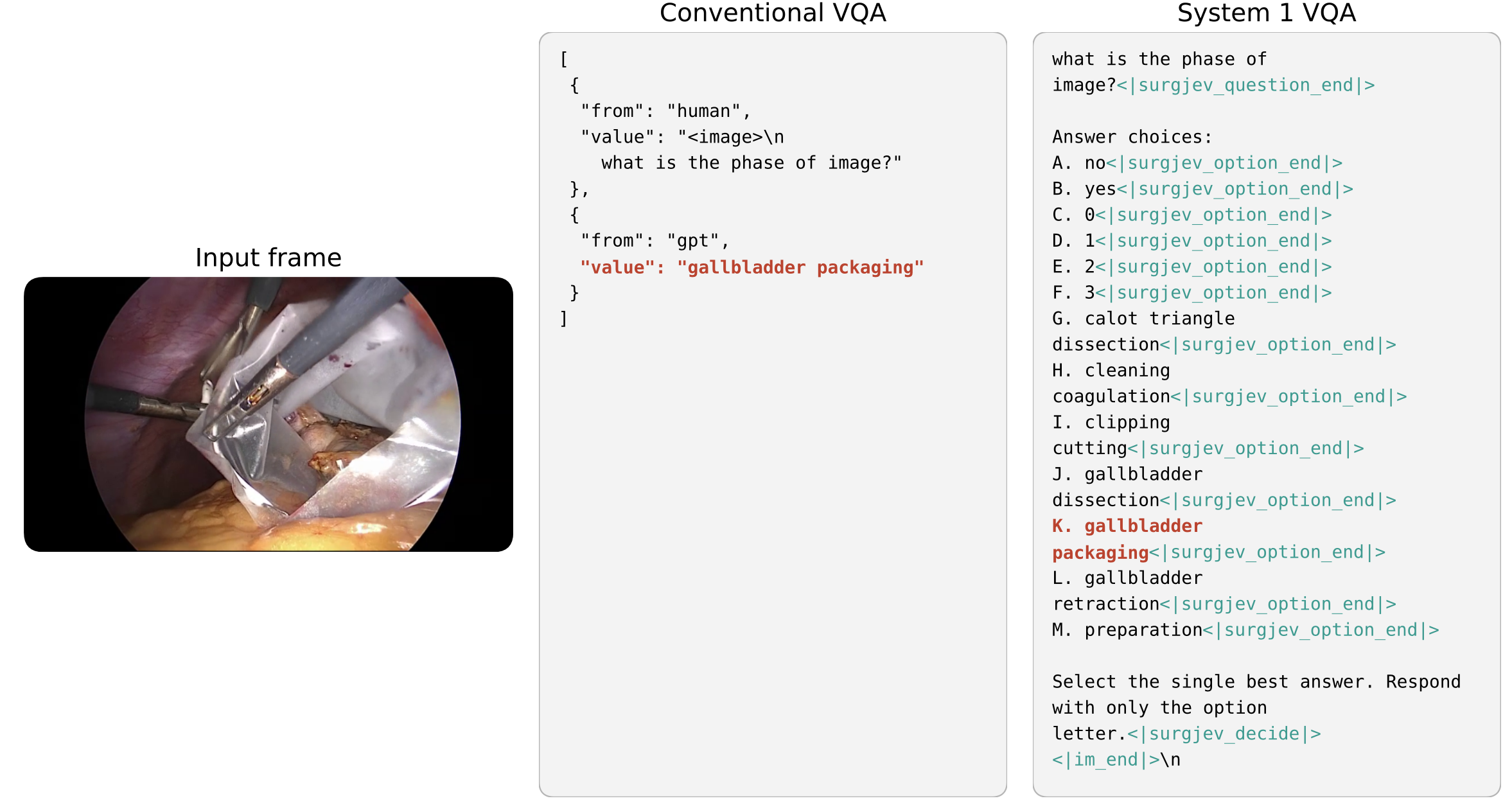}
        \caption{\textbf{Conventional vs.\ System~1 VQA sample annotation.}
    \emph{Left:} the input frame. \emph{Middle:} the conventional surgical VQA sample, a free-form
    human/assistant conversation in which the model generates the answer text (red).
    \emph{Right:} the same sample as a System~1 closed-set prompt. The question is followed by every
    answer label of the dataset as a lettered option. Special marker tokens close the question
    (\texttt{<|surgjev\_question\_end|>}) and each option (\texttt{<|surgjev\_option\_end|>}), and
    \texttt{<|surgjev\_decide|>} marks where the model makes its decision (red).}
    \label{fig:system1_vqa}
\end{figure}

Table~\ref{tab:datasets} summarizes the resulting datasets, while Figure~\ref{fig:system1_vqa} shows an example of System 1 Surgical VQA.

\begin{table}[h]
\centering
\caption{Dataset statistics. Q types: question types. Classes: distinct answers over the kept question types. Train/Val/Test QAs: represents the training, validation and test represent question--answer pairs. }
\label{tab:datasets}
\begin{tabular}{lrrrrr}
\toprule
Dataset & Q types & Classes & Train QAs & Val QAs & Test QAs \\
\midrule
EndoVis18 & 3 & 18 & 7,201 & 1,813 & 2,769 \\
Endoscapes & 11 & 22 & 9,870 & 2,497 & 2,402 \\
Endoscapes-D & 11 & 22 & 9,870 & 2,497 & 2,402 \\
Kvasir & 10 & 19 & 21,968 & 5,490 & 6,866 \\
Cholec80 & 3 & 13 & 27,270 & 6,816 & 9,096 \\
\midrule
\textbf{Total} &  &  & 76,179 & 19,113 & 23,535 \\
\bottomrule
\end{tabular}
\end{table}

\end{document}